\documentclass[conference]{IEEEtran}
\IEEEoverridecommandlockouts
\usepackage[english]{babel}

\usepackage{type1cm} 
\usepackage{graphicx} 
\usepackage{xspace} 
\usepackage{balance} 
\usepackage{booktabs} 
\usepackage{multirow} 
\usepackage[font={bf}, tableposition=top]{caption} 
\usepackage{subcaption} 
\usepackage{bold-extra} 
\usepackage{algorithm}
\usepackage{algorithmic}
\usepackage{microtype} 
\usepackage{siunitx} 
\usepackage{xfrac} 
\usepackage{amsmath}
\usepackage{amssymb}
\usepackage{mathtools}
\usepackage{amsfonts}
\usepackage{amsthm}
\usepackage{bbm}
\usepackage[hyphens]{url} 
\usepackage[bookmarks, pdftex, colorlinks=true]{hyperref} 
\usepackage{cleveref} 
\usepackage{csquotes}
\usepackage{bm}
\usepackage{xspace}
\usepackage{physics}
\usepackage{newunicodechar}
\newunicodechar{⟓}{\ensuremath{\uplus}}
\usepackage{tikz}
\usetikzlibrary{positioning}
\usetikzlibrary{bayesnet}
\usetikzlibrary{arrows}
\usetikzlibrary{shapes}
\usetikzlibrary{fit}
\usepackage{tikz-cd}
\usepackage{bbold}
\usetikzlibrary{calc, positioning, arrows.meta, shapes.geometric, fit, backgrounds}
\usepackage{pgf}
\usepackage{tikz-3dplot}
\usepackage{tcolorbox}
\usepackage{pgfplots}
\pgfplotsset{compat=1.18}

\newcommand{\spara}[1]{\smallskip\noindent\textbf{#1}}

\usepackage[dvipsnames]{xcolor}
\hypersetup{
   bookmarks, pdftex,
   colorlinks=true,
   pagebackref=true, backref=page,
   linkcolor={red!50!black},
   filecolor={green!50!black},
   citecolor={green!50!black}, 
   urlcolor={blue!80!black},
}

\graphicspath{{fig}}

\theoremstyle{plain}

\newtheorem{lemma}{Lemma}

\newtheorem{definition}{Definition}

\DeclareMathOperator*{\argmin}{arg\,min}

\newcommand{\reall}{\ensuremath{\mathbb{R}}\xspace}

\newcommand{\x}{\ensuremath{\mathbf{x}}\xspace}

\definecolor{mypurple}{RGB}{254, 68, 218}

\usepackage{cite}
\usepackage{amsmath,amssymb,amsfonts}
\usepackage{algorithmic}
\usepackage{graphicx}
\usepackage{textcomp}
\usepackage{xcolor}
\def\BibTeX{{\rm B\kern-.05em{\sc i\kern-.025em b}\kern-.08em
    T\kern-.1667em\lower.7ex\hbox{E}\kern-.125emX}}
\begin{document}

\title{Sheaf Dictionary Learning for Heterogeneous\\ Network Signals
\thanks{The work was supported by Huawei Technology France SASU under Grant N. Tg20250616041, and by the SNS JU project 6G-GOALS under the EU’s Horizon program
Grant Agreement No 101139232.}
}
\author{
\IEEEauthorblockN{
Leonardo Di Nino\IEEEauthorrefmark{1}\IEEEauthorrefmark{2},
Lorenzo Marinucci\IEEEauthorrefmark{1}\IEEEauthorrefmark{3},
Gabriele D'Acunto\IEEEauthorrefmark{1}\IEEEauthorrefmark{2},\\
Sergio Barbarossa\IEEEauthorrefmark{1},
Paolo Di Lorenzo\IEEEauthorrefmark{1}\IEEEauthorrefmark{2} \vspace{.2cm}
}

\IEEEauthorblockA{
\IEEEauthorrefmark{1}DIET  Dept., Sapienza University of Rome, Italy \;\\
\IEEEauthorrefmark{2} National Inter-University Consortium for Telecommunications (CNIT),
Parma, Italy\;\\
\IEEEauthorrefmark{3} Statistical Sciences Dept., Sapienza University of Rome, Italy
}

\IEEEauthorblockA{
\{leonardo.dinino,
l.marinucci,
gabriele.dacunto,
paolo.dilorenzo,
sergio.barbarossa\}@uniroma1.it \vspace{-.2cm}
}
}

\maketitle

\begin{abstract}
Graph dictionary learning builds representation atoms from graph filters, so coding reflects the sparse superposition of localized processes and in this sense it shapes the representation task through the geometric properties of the network itself. However, graph-based models are limited to modeling scalar signals interacting through scalar edge weights. In this paper, we extend dictionary learning to network sheaves, which equip a network with vector spaces on nodes and edges and with linear maps describing how information propagates between them. We preserve the topology-aware structure of graph-based methods by embedding the sheaf into the dictionary itself, built as a concatenation of sheaf convolutional filters. This enables the sparse representation of a broader class of signals, heterogeneous both in their local structure on the nodes and in the processes coupling them. Additionally, our framework handles partial information settings, in which either the sheaf or the network connectivity is not known a priori. 
When tested on synthetic data with varying sample sizes and sparsity levels, our method performs comparably to an oracle method equipped with the ground-truth dictionary. 
\end{abstract}

\vspace{.2cm}
\begin{IEEEkeywords}
Graph Signal Processing, Sheaf Signal Processing, Dictionary Learning.
\end{IEEEkeywords}

\section{Introduction}

Dictionary learning \cite{tovsic2011dictionary} seeks a sparse representation of signals by jointly learning a representation basis, the dictionary, and the sparse codes of the signals over it. Unlike off-the-shelf bases, a learned dictionary adapts to patterns in the observed data that fixed transforms fail to capture. Thus, ideally its atoms should embed the generative process of the observations, possibly encoding prior assumptions or modeling choices.
In graph signal processing (GSP), this translates for example into dictionaries reflecting diffusion processes \cite{thanou2017learning} or the spectral content of the graph itself \cite{zhang2012learning}. Building on well-established localization results for graph signals via generalized translation \cite{hammond2011wavelets}, graph dictionary learning can be recast as the design problem of a filter bank \cite{thanou2014learning}: the atoms are the filter responses to impulses localized at the nodes, thus encoding the process at different scales in the vertex domain, while the filter parametrization determines the complexity of the spectral behaviors that can be captured \cite{shuman2016vertex}.
This approach is highly efficient and topologically informed, but inherits the structural limitations of GSP itself: signals are scalar quantities on the nodes, and the graph Laplacian couples them only through scalar edge weights. As such, it cannot model processes in which each node carries multidimensional data and information is \textit{transformed}, rather than merely weighted, as it propagates across edges.
Cellular sheaves \cite{curry2014sheaves, hansen2020laplacians} have recently attracted growing interest as a way to equip a network with \textit{locally structured} data, i.e., vector spaces attached to nodes and edges, together with \textit{consistency relations}, i.e., linear maps specifying how information should propagate through the network \cite{d2026sheaf}. This enables the consistent modeling of a much richer class of signals over networks, such as vector fields \cite{battiloro2024tangent} or infinite-dimensional functions \cite{tandon2026consistent}. To the best of our knowledge, dictionary learning for signals defined over network sheaves has not yet been addressed in the literature.

\spara{Contributions.}
To fill this gap, we propose a structured dictionary learning framework that leverages the underlying sheaf geometry while accommodating different degrees of prior knowledge about the system. Our main contributions are twofold:
\emph{(i)} building on a generalized notion of localization, we extend dictionary learning to network sheaves, enabling a topology-aware sparse representation of signals that are locally structured and coupled by consistency relations; \emph{(ii)} since sheaves are typically inferred from data, either by statistical estimation \cite{di2024learning,di2026structured} or as learnable components of neural architectures \cite{tandon2026consistent}, we extend our framework to accommodate partial information scenarios. 
In the spirit of task-driven topology learning \cite{grimaldi2025topological,marinucci2026topological}, we develop strategies to mitigate the ill-posedness arising from the joint estimation of the dictionary, the sparse codes, and the underlying sheaf Laplacian, thereby introducing the first framework for task-driven sheaf learning.
\section{Background}

This section provides the background on network sheaves to pose the sheaf dictionary learning problem formulation.

\begin{definition}[Network Sheaf]
Given a graph $G(\mathcal{V},\mathcal{E})$ over a set of nodes $\mathcal{V}$ and set of edges $\mathcal{E}$, a network sheaf $\mathcal{F}(G)$ is defined by the following assignments:
\begin{itemize}
    \item A vector space $\mathcal{F}(v)\cong \reall^{d_v}$ for each node $v \in V$, called node stalk;
    \item A vector space $\mathcal{F}(e)\cong \reall^{d_e}$ for each edge $e \in E$, called edge stalk;
    \item A linear map $\mathcal{F}_{v \trianglelefteq e}$ for each node-edge incidence pair $v \trianglelefteq e$, called restriction map.
\end{itemize}
\end{definition}
Let $\sum_{v \in V}d_v = N$. 
A node signal is a vector $\x \in \reall^N$ given by the concatenation of the node stalk valuation, viz. $\x_v \in \reall^{d_v}$, for all $v \in V$; conversely, we denote by $[\mathbf{x}]_v\in \mathbb{R}^{d_v}$ a node signal as restricted to the node stalk at $v$. The space of node signals is then $\mathcal{C}^0_{\mathcal{F}}\triangleq \bigoplus_{v\in V}\mathcal{F}(v)$, that is, the direct sum of all the node stalks.
Similarly, the space of edge signals is $\mathcal{C}^1_{\mathcal{F}}\triangleq \bigoplus_{e\in E}\mathcal{F}(e)$. 

The coboundary operator $\boldsymbol{\delta}:\mathcal{C}^0_\mathcal{F} \rightarrow \mathcal{C}^1_{\mathcal{F}}$ maps node signals to the edge stalks. 
It collects the action of all the restriction maps, reading edge wise as a discrete gradient \cite{grady2010discrete} on $\mathbf{x}\in\mathcal{C}^0_\mathcal{F}$:
\begin{equation}
    (\boldsymbol{\delta}\mathbf{x})_e\triangleq \mathcal{F}_{u\trianglelefteq e}[\mathbf{x}]_u - \mathcal{F}_{v\trianglelefteq e}[\mathbf{x}]_v.
\end{equation}
From this operator, we obtain the sheaf Laplacian operator via the adjoint of $\delta$ under canonical inner product. 

\begin{definition}[Sheaf Laplacian]
Given a network sheaf $\mathcal{F}(G)$, the Sheaf Laplacian $\mathbf{L}_{\mathcal{F}}:\mathcal{C}^0_{\mathcal{F}}\rightarrow \mathcal{C}^0_{\mathcal{F}}$, $\mathbf{L}_{\mathcal{F}} \in \reall^{N \times N}$ reads as:
\begin{equation}\label{eq:sheaf_Laplacian}
    \mathbf{L}_{\mathcal{F}}\triangleq \boldsymbol{\delta}^\top\boldsymbol{\delta}
\end{equation}
whose blocks satisfy:
\begin{equation}
[\mathbf{L}_\mathcal{F}]_{u,u} = \sum_{u \trianglelefteq e} \mathcal{F}_{u \trianglelefteq e}^\top \mathcal{F}_{u \trianglelefteq e}, ; \ \ [\mathbf{L}_\mathcal{F}]_{u,v} = - \mathcal{F}_{u\trianglelefteq e}^\top \mathcal{F}_{v\trianglelefteq e}. \label{eq:Laplacian_block}
\end{equation}
\end{definition}

To avoid identifiability issues and ill-posedness, we restrict the restriction
maps to be isometries onto their image, i.e., to have orthonormal columns.
For each edge $e\sim(u,v)$ this requires the edge stalk to be at least as large as the
larger of the two node stalks,
\begin{equation}\label{eq:edge-dim}
    \mathrm{dim}(\mathcal{F}(e))\;\ge\;\max\big(\mathrm{dim}(\mathcal{F}(u)),\mathrm{dim}(\mathcal{F}(v))\big),
\end{equation}
so that both node stalks can be isometrically embedded into a common edge space. Following~\cite{d2025networks, d2026sheaf}, we orient each edge as $e=(u,v)$ with
$d_u\le d_v$ (arbitrarily if $d_u=d_v$) and take the smallest admissible edge stalk in~\eqref{eq:edge-dim},
$\mathcal{F}(e)\cong\mathbb{R}^{d_v}$. The two restriction maps of $e$ are then
\begin{equation}\label{eq:two-maps}
    \mathcal{F}_{v\trianglelefteq e}=\mathbf{O}_e\in\mathrm{O}(d_v),\qquad
    \mathcal{F}_{u\trianglelefteq e}=\mathbf{W}_e\in\mathrm{St}(d_v,d_u),
\end{equation}
where $\mathrm{St}(n,p)=\{\mathbf{X}\in\mathbb{R}^{n\times p}:\mathbf{X}^\top\mathbf{X}=\mathbf{I}_p\}$, $p\le n$,
is the Stiefel manifold and $\mathrm{O}(d)=\mathrm{St}(d,d)$ the orthogonal group. 

As written, the pair~\eqref{eq:two-maps} is redundant: $\mathrm{O}(d_v)$ acts transitively
on $\mathrm{St}(d_v,d_u)$ and preserves norms, so
$$\|\mathbf{O}_e\mathbf{x}_v-\mathbf{W}_e\mathbf{x}_u\|_2=\|\mathbf{x}_v-\mathbf{V}_e\mathbf{x}_u\|_2$$
with $\mathbf{V}_e:=\mathbf{O}_e^\top\mathbf{W}_e\in\mathrm{St}(d_v,d_u)$. Equivalently, rotating each edge stalk by
$\mathbf{O}_e^\top$ left-multiplies the coboundary by an orthogonal block-diagonal matrix, which leaves
$\mathbf{L}_{\mathcal{F}}=\boldsymbol{\delta}^\top\boldsymbol{\delta}$ unchanged. Without loss of generality we therefore write
\begin{equation}\label{eq:restriction_maps_geometry}
    \mathcal{F}_{v\trianglelefteq e}=\mathbf{I}_{d_v},\qquad
    \mathcal{F}_{u\trianglelefteq e}=\mathbf{V}_e\in\mathrm{St}(d_v,d_u),
\end{equation}
so a single Stiefel matrix per edge is learned, isometrically embedding the
lower-dimensional stalk $\mathcal{F}(u)$ into $\mathcal{F}(v)$: when all stalks share the same dimension $d$, then
$\mathbf{V}_e\in\mathrm{O}(d)$, the edge contribution does not depend on orientation, and the sheaf
reduces to a discrete vector bundle~\cite{battiloro2024tangent}.

\section{Sheaf Dictionary Learning}
Given the data matrix $\mathbf{X}=[\mathbf{x}_1,\dots,\mathbf{x}_T]$ collecting the node signals observed over a possibly unknown sheaf, and the corresponding sparse code matrix $\mathbf{S}=[\mathbf{s}_1,\dots,\mathbf{s}_T]$, we start from a classic dictionary learning problem~\cite{tovsic2011dictionary}, given as:
\begin{equation*}
    \begin{aligned}
        \underset{\mathbf{D},\mathbf{S}}{\mathrm{min}} \quad &\|\mathbf{X}-\mathbf{DS}\|_{\mathrm{F}}^2 \\
        \mathrm{s.t.} \quad & \|\mathbf{s}_t\|_0\leq T_0, \quad t=1,\dots,T.
    \end{aligned}
    \tag{P1}\label{eq:P1}
\end{equation*}
where we aim at learning jointly the representation dictionary $\mathbf{D}$ and the codes $\mathbf{S}$ for the signals over it with a certain degree of maximum sparsity $T_0$ by minimizing the reconstruction error over the data matrix.
An unstructured $\mathbf{D}$ ignores the sheaf entirely. We instead want atoms shaped by $\mathbf{L}_{\mathcal{F}}$ in (\ref{eq:sheaf_Laplacian}). The starting point is the following localization property of the sheaf Laplacian. Let $\mathbf{e}^{v,i}\in\mathbb{R}^{N}$ denote the impulse localized on the $i$-th coordinate of the stalk at node $v$, i.e., $[\mathbf{e}^{v,i}]_v = \mathbf{e}^i\in\mathbb{R}^{d_v}$, with $\mathbf{e}^i$ being the $i$-th element of the canonical basis of $\mathbb{R}^{d_v}$. Let $\rho(u,v)$ be the shortest-path distance on the base graph.

\begin{lemma}[Localization]\label{lem:localization}
For every $k\geq 0$, $[\mathbf{L}_{\mathcal{F}}^k]_{uv} = \mathbf{0}_{d_u\times d_v}$ whenever $\rho(u,v) > k$. Consequently, for any polynomial $H(\mathbf{L}_{\mathcal{F}}) = \sum_{k=0}^{K}\theta_k \mathbf{L}_{\mathcal{F}}^k$, the response to an impulse at $(v,i)$ restricted to the stalk at node $u$ reads
\begin{equation}
    \left[H(\mathbf{L}_{\mathcal{F}})\, \mathbf{e}^{v,i}\right]_u = \sum_{k=\rho(u,v)}^{K} \theta_{k} \left[\mathbf{L}_{\mathcal{F}}^k\right]_{u,v} \mathbf{e}^i \;\in\; \mathbb{R}^{d_u},
    \label{eq:atom_stalk}
\end{equation}
and is therefore supported on the stalks of the $K$-hop neighborhood $\mathcal{N}_K(v)$.
\end{lemma}

\begin{proof}
Proof follows from \cite{thanou2017learning}.
\end{proof}

Following~\cite{thanou2014learning}, Lemma~\ref{lem:localization} suggests building the dictionary from polynomials in $\mathbf{L}_{\mathcal{F}}$. The degree $K$ directly controls the spatial extent of each atom, while the polynomial parametrization itself gives control over its spectral behavior. Consider the spectral decomposition $\mathbf{L}_{\mathcal{F}} = \sum_{j=1}^{q} \bar{\lambda}_j \mathbf{P}_j$,
where $\bar{\lambda}_1 < \dots < \bar{\lambda}_q$ are the $q \leq N$ distinct eigenvalues of $\mathbf{L}_{\mathcal{F}}$ and $\{\mathbf{P}_j\}_{j=1}^q$ are the orthogonal projectors onto the corresponding eigenspaces~\cite{d2026sheaf}. Any spectral filter then reads $H(\mathbf{L}_{\mathcal{F}}) = \sum_{j=1}^{q} h(\bar{\lambda}_j)\mathbf{P}_j$, and depends on the kernel $h(\cdot)$ only through its values on $\{\bar{\lambda}_j\}_{j=1}^q$. Hence, by the Cayley--Hamilton theorem~\cite{horn2012matrix}, applied in its minimal-polynomial form, every such filter coincides with a polynomial in $\mathbf{L}_{\mathcal{F}}$ of degree at most $q-1$, whose coefficients follow by interpolating $h(\cdot)$ on the distinct eigenvalues. We then construct a structured dictionary 
$\mathbf{D}_{\mathcal{F}} = [\mathbf{D}_1, \dots, \mathbf{D}_R]$ 
by concatenating $R$ subdictionaries, each defined as a polynomial 
filter in the sheaf Laplacian $\mathbf{L}_{\mathcal{F}}$ and 
parameterized by the coefficients 
$\boldsymbol{\Theta}_r = [\theta_{r0}, \dots, \theta_{rK}]$, namely,
\begin{equation}
    \mathbf{D}_r(\boldsymbol{\Theta}_r,\mathbf{L}_{\mathcal{F}})
    = H_r(\mathbf{L}_{\mathcal{F}})
    = \sum_{k=0}^{K} \theta_{rk}\mathbf{L}_{\mathcal{F}}^k,
    \quad r=1,\dots,R.
    \label{eq:subdict}
\end{equation}
Depending on the application context, prior knowledge can include (i) both the network topology and the restriction maps, (ii) only the edge set, or (iii) neither of the two. To account for this diverse degree of prior information, we need a careful design of the set of feasible sheaf Laplacians.

Let $\overline{\mathcal{E}}$ be the set of all candidate edges; consistently with~\eqref{eq:restriction_maps_geometry}, we define the feasible set for $\mathbf{L}_{\mathcal{F}}$ as:
\begin{align} \nonumber
    \mathcal{S}_{\mathcal{F}} = \Big\{ & \mathbf{L}_{\mathcal{F}} = \boldsymbol{\delta}^\top \boldsymbol{\delta} \;:\;
        (\boldsymbol{\delta}\mathbf{x})_e = \sqrt{a_e} \left( \mathbf{V}_e \mathbf{x}_u - \mathbf{x}_v \right),
        \\ \nonumber
        & \mathbf{V}_e \in \mathrm{St}(d_v, d_u),
        \ \quad \forall\, e = (u,v) \in \overline{\mathcal{E}}, \\ \nonumber
        & \mathbf{a} \in \{0,1\}^{|\overline{\mathcal{E}}|}
        ,\mathbf{1}^\top \mathbf{a} = m
    \;\Big\}
    \label{eq:feasible_set}
\end{align}
where the constraints $\mathbf{a}\in\{0,1\}^{\overline{\mathcal{E}}}, \mathbf{1}^\top\mathbf{a}=m$ set a volume constraint on the graphs in terms of number of edges.
The sheaf Laplacian decomposes as $\mathbf{L}_{\mathcal{F}} = \sum_{e \in \overline{\mathcal{E}}} a_e \mathbf{L}_e$, where, denoting by $\mathbf{E}_u \in \mathbb{R}^{N \times d_u}$ the canonical injection of the stalk at $u$ into $\mathcal{C}^0_{\mathcal{F}}$, we have
\begin{equation}\label{eq:edge_blocks}
    \mathbf{L}_e = \left( \mathbf{E}_u \mathbf{V}_e^\top - \mathbf{E}_v \right)\left( \mathbf{V}_e \mathbf{E}_u^\top - \mathbf{E}_v^\top \right).
\end{equation}
Using $\mathbf{V}_e^\top \mathbf{V}_e = \mathbf{I}_{d_u}$, the nonzero blocks of $\mathbf{L}_e$ are:
\begin{equation}\label{eq:blocks}
    \begin{bmatrix}
        [\mathbf{L}_e]_{uu} & [\mathbf{L}_e]_{uv} \\
        [\mathbf{L}_e]_{vu} & [\mathbf{L}_e]_{vv}
    \end{bmatrix}
    =
    \begin{bmatrix}
        \mathbf{I}_{d_u} & -\mathbf{V}_e^\top \\
        -\mathbf{V}_e & \mathbf{I}_{d_v}
    \end{bmatrix},
\end{equation}
By plugging the dictionary definition into \eqref{eq:P1}, the whole optimization problem would be parametrized by the sheaf Laplacian $\mathbf{L}_{\mathcal{F}}$ and the filter taps $\boldsymbol{\Theta}=[\boldsymbol{\Theta}_1,...,\boldsymbol{\Theta}_R]$, together with the sparse codes $\mathbf{S}$:
\begin{align} \nonumber
\underset{\mathbf{L}_{\mathcal{F}},\boldsymbol{\Theta},\mathbf{S}}{\mathrm{min}} \quad & \Big\|\mathbf{X}-\sum_{r=1}^R\mathbf{D}_r(\boldsymbol{\Theta}_r,\mathbf{L}_{\mathcal{F}})\mathbf{S}_r\Big\|_\mathrm{F}^2 + \lambda\sum_{r=1}^R\Big\|\boldsymbol{\Theta}_r\Big\|_2^2 \\ \nonumber
\mathrm{s.t.} \quad 
& \Big\|[\mathbf{S}]_{:,t}\Big\|_0\leq T_0, \qquad t=1,...,T\\
\nonumber
& \mathbf{L}_{\mathcal{F}}\in\mathcal{S}_{\mathcal{F}} \\ \nonumber 
& \mathbf{0} \preceq\mathbf{D}_r\preceq c\mathbf{I}, \qquad r=1,...,R \\ \nonumber
& (c-\epsilon)\mathbf{I} \preceq\sum_{r}\mathbf{D}_r\preceq(c+\epsilon)\mathbf{I} 
    \tag{P2}\label{eq:P2}
\end{align}
where the last two constraints, similarly to \cite{thanou2014learning,grimaldi2025topological} are meant to preserve the structure of a tight frame of the overall dictionary.

\section{Algorithmic Solution}

The problem in \eqref{eq:P2} is highly non-convex due to the coupling between the sheaf Laplacian, the filter coefficients, and the sparse codes, as well as the non-convexity of the feasible set. To tackle these challenges, in the sequel, we introduce an efficient alternating optimization scheme.

\subsection{Sub-problem 1: Filter coefficients}

Fixing $\mathbf{S}$ and $\mathbf{L}_{\mathcal{F}}$, the problem reduces to
\begin{align} \nonumber
\underset{\boldsymbol{\Theta}}{\mathrm{min}} \quad & \Big\|\mathbf{X}-\sum_{r=1}^R\mathbf{D}_r(\boldsymbol{\Theta}_r,\mathbf{L}_{\mathcal{F}})\mathbf{S}_r\Big\|_\mathrm{F}^2 + \lambda\|\boldsymbol{\Theta}\|_2^2 \\ \nonumber
\mathrm{s.t.} \quad & \mathbf{0} \preceq\mathbf{D}_r\preceq c\,\mathbf{I}, \quad r=1,\dots,R, \\
& (c-\epsilon)\mathbf{I} \preceq\textstyle\sum_{r}\mathbf{D}_r\preceq(c+\epsilon)\mathbf{I},
\end{align}
which is a semidefinite program in $\boldsymbol{\Theta}$; as in~\cite{thanou2014learning,grimaldi2025topological}, we can rewrite it as a quadratic program for more efficient implementation.

\subsection{Sub-problem 2: Sparse coding}

Fixing $\boldsymbol{\Theta}$ and $\mathbf{L}_{\mathcal{F}}$, and letting $\mathbf{D} = [\mathbf{D}_1, \dots, \mathbf{D}_R] \in \mathbb{R}^{N \times RN}$, the problem reduces to
\begin{align} \nonumber
\underset{\mathbf{S}}{\mathrm{min}} \quad & \big\|\mathbf{X} - \mathbf{D}\mathbf{S}\big\|_\mathrm{F}^2 \\
\mathrm{s.t.} \quad & \big\|[\mathbf{S}]_{:,t}\big\|_0 \leq T_0, \quad t = 1, \dots, T,
\end{align}
which decouples across the $T$ signals and is solved column-wise by orthogonal matching pursuit (OMP)~\cite{tropp2007signal}. To ensure a scale-invariant atom selection, OMP is run on the normalized dictionary $\mathbf{D}_w = \mathbf{D}\boldsymbol{\Omega}$, where $\boldsymbol{\Omega} = \mathrm{diag}(1/\|[\mathbf{D}]_{:,j}\|_2)$, and its output $\mathbf{S}_w$ is mapped back as $\mathbf{S} = \boldsymbol{\Omega}\mathbf{S}_w$, which preserves the support and guarantees $\mathbf{D}\mathbf{S} = \mathbf{D}_w\mathbf{S}_w$~\cite{grimaldi2025topological}. In our implementation, OMP stops on a reconstruction-error termination criterion, without knowledge of $T_0$.

\subsection{Sub-problem 3: Sheaf Laplacian}

Fixing $\boldsymbol{\Theta}$ and $\mathbf{S}$, the problem in $\mathbf{L}_{\mathcal{F}}$ reads as:
\begin{equation}
    \underset{\mathbf{L}_{\mathcal{F}} \in \mathcal{S}_{\mathcal{F}}}{\mathrm{min}} \quad
    f(\mathbf{L}_{\mathcal{F}}) = \Big\| \mathbf{X} - \sum_{r=1}^{R} \sum_{k=0}^{K} \theta_{rk}\, \mathbf{L}_{\mathcal{F}}^k \mathbf{S}_r \Big\|_\mathrm{F}^2 .
    \label{eq:P3}
\end{equation}
Following~\cite{thanou2017learning}, we minimize~\eqref{eq:P3} by majorization-minimization\cite{sun2016majorization}. At iteration $t$, $f$ is majorized by its regularized linearization around the current iterate:
\begin{equation}
    g^{(t)}(\mathbf{L}_{\mathcal{F}}) = f(\mathbf{L}_{\mathcal{F}}^{(t)}) + \big\langle \mathbf{L}_{\mathcal{F}} - \mathbf{L}_{\mathcal{F}}^{(t)}, \nabla f(\mathbf{L}_{\mathcal{F}}^{(t)}) \big\rangle + \frac{\beta}{2} \big\|\mathbf{L}_{\mathcal{F}} - \mathbf{L}_{\mathcal{F}}^{(t)}\big\|_\mathrm{F}^2,
    \label{eq:surrogate}
\end{equation}
Letting $\mathbf{Y} = \mathbf{X} - \sum_r \mathbf{D}_r \mathbf{S}_r$ be the residual, the gradient of $f$ is:
\begin{equation}
    \nabla f(\mathbf{L}_{\mathcal{F}}) = -2\, \mathrm{sym}\Big( \sum_{r=1}^{R} \sum_{k=1}^{K} \theta_{rk} \sum_{j=0}^{k-1} \mathbf{L}_{\mathcal{F}}^{j}\, \mathbf{Y}\, \mathbf{S}_r^\top \mathbf{L}_{\mathcal{F}}^{k-1-j} \Big)\,.
    \label{eq:gradient}
\end{equation}
Completing the square, minimizing~\eqref{eq:surrogate} over 
$\mathcal{S}_{\mathcal{F}}$ amounts to projecting the 
unconstrained gradient step onto the set of feasible sheaf Laplacians:
\begin{equation}
    \mathbf{L}_{\mathcal{F}}^{(t+1)} =
    \underset{\mathbf{L}_{\mathcal{F}}\in\mathcal{S}_{\mathcal{F}}}
    {\mathrm{arg\,min}}\; 
    \big\|\mathbf{L}_{\mathcal{F}}-\mathbf{Z}\big\|_\mathrm{F}^2,
    \quad
    \mathbf{Z}=\mathbf{L}_{\mathcal{F}}^{(t)}
    -\frac{1}{\beta}\nabla f(\mathbf{L}_{\mathcal{F}}^{(t)}),
    \label{eq:projection}
\end{equation}
The block structure of the sheaf Laplacian allows us to decouple the estimation of the restriction maps from that of the edge 
selectors. Indeed, by~\eqref{eq:edge_blocks}--\eqref{eq:blocks}, 
the diagonal blocks depend only on the node degrees 
$\deg_{\mathbf{a}}(u)=\sum_{e\ni u}a_e$, whereas each off-diagonal 
block depends only on the corresponding selector $a_e$ and map 
$\mathbf{V}_e$. Exploiting symmetry and the isometry constraint 
$\|\mathbf{V}_e\|_\mathrm{F}^2=d_u$ for $d_u\leq d_v$, the 
objective in~\eqref{eq:projection} reads as:
\begin{align}
    \sum_{u\in\mathcal{V}}
    \big\|\deg_{\mathbf{a}}(u)\mathbf{I}_{d_u}
    -[\mathbf{Z}]_{uu}\big\|_\mathrm{F}^2 +2 \hspace{-.4cm}\sum_{e=(u,v)\in\overline{\mathcal{E}}} \hspace{-.4cm}
    \Big(d_u a_e^2
    -2a_e\langle\mathbf{V}_e,\mathbf{C}_e\rangle\Big)
    \label{eq:proj_expanded}
\end{align}
up to additive constants, where $\mathbf{C}_e=-[\mathbf{Z}]_{vu}$. Since $a_e\geq 0$,  each restriction map can be optimized independently of the other  maps and of the edge selectors by solving a Procrustes problem 
over the Stiefel manifold:
\begin{equation}
    \mathbf{V}_e^\star =
    \underset{\mathbf{V}_e\in\mathrm{St}(d_v,d_u)}{\mathrm{arg\,max}}\;
    \langle\mathbf{V}_e,\mathbf{C}_e\rangle
    =\mathbf{A}_e\mathbf{B}_e^\top,
    \quad
    \langle\mathbf{V}_e^\star,\mathbf{C}_e\rangle
    =\|\mathbf{C}_e\|_*,
    \label{eq:procrustes}
\end{equation}
where $\mathbf{C}_e=\mathbf{A}_e\boldsymbol{\Sigma}_e
\mathbf{B}_e^\top$ is the thin SVD.  Having eliminated the restriction maps analytically, by expanding the diagonal terms 
in~\eqref{eq:proj_expanded} and substituting the optimal maps 
from~\eqref{eq:procrustes}, the edge selectors solve
\begin{equation}
    \underset{\mathbf{a}\in\{0,1\}^{|\overline{\mathcal{E}}|},
    \;\mathbf{1}^\top\mathbf{a}=m}{\mathrm{min}}\;\;
    \mathbf{a}^\top
    \big(\mathbf{M}^\top\mathbf{N}\mathbf{M}
    +2\boldsymbol{\Delta}\big)\mathbf{a}
    -2\mathbf{a}^\top
    \big(\mathbf{M}^\top\mathbf{z}+2\boldsymbol{\nu}\big),
    \label{eq:edge_qp}
\end{equation}
where $\mathbf{M}$ is the unsigned incidence matrix, $\mathbf{N}=\mathrm{diag}(\{d_u\}_{u\in\mathcal{V}})$,
$\boldsymbol{\Delta}=\mathrm{diag}
(\{\min(d_u,d_v)\}_{e\in\overline{\mathcal{E}}})$, 
$z_u=\mathrm{tr}([\mathbf{Z}]_{uu})$, and 
$\nu_e=\|\mathbf{C}_e\|_*$. Since the quadratic term is 
positive definite, we solve the convex relaxation 
of~\eqref{eq:edge_qp} over
$\{\mathbf{a}\in[0,1]^{|\overline{\mathcal{E}}|}:
\mathbf{1}^\top\mathbf{a}=m\}$ by projected gradient.

\subsection{On the initialization of $\mathbf{L}_\mathcal{F}$}

Assuming a joint Laplace distribution on the codes \cite{thanou2017learning}, $\mathbb{E}[\mathbf{s}\mathbf{s}^\top]\propto\mathbf{I}$, thus under the signal model $\mathbf{x}=\mathbf{Ds}$:
\begin{equation}
\mathbb{E}[\mathbf{x}\mathbf{x}^\top]\propto\sum_{r=1}^R\mathbf{D}_r^2=\sum_{r=1}^R\Big(\sum_{k=0}^K\theta_{r,j}\mathbf{L}_{\mathcal{F}}^k\Big)^2=\sum_{k=0}^{2K}\alpha_k\mathbf{L}_{\mathcal{F}}^k,
\end{equation}
i.e., the covariance is a polynomial in $\mathbf{L}_\mathcal{F}$ and thus commutes with it. In the spirit of spectral templates~\cite{segarra2017network}, we initialize
\begin{equation}
\mathbf{L}_\mathcal{F}^{(0)}=\argmin_{\mathbf{L}_\mathcal{F}\in\mathcal{S}_\mathcal{F}}\ \|\mathbf{L}_\mathcal{F}\hat{\mathbf{C}}-\hat{\mathbf{C}}\mathbf{L}_\mathcal{F}\|_F^2,
\end{equation}
with $\hat{\mathbf{C}}$ the empirical covariance. The problem can be solved by leveraging the MM strategy developed in the previous section, but it is informative only when $\hat{\mathbf{C}}$ has a well-separated spectrum.

\subsection{Discrete Local Search for the Maps}

The problem is non-convex and the alternating procedure may stall with a few restriction maps off by large rotations or reflections. For $d=2,3$ we escape such stalls via a discrete local search, triggered once a patience on non-improving iterations is hit. Candidates are scored by the fitting error 
$\mathcal{J}(\tilde{\mathbf{L}}_{\mathcal{F}})=\|\mathbf{X}-\sum_{r=1}^{R}\mathbf{D}_r(\boldsymbol{\Theta}_r,\tilde{\mathbf{L}}_{\mathcal{F}})\mathbf{S}_r\|_F^2$ at perturbed Laplacians $\tilde{\mathbf{L}}_{\mathcal{F}}$, obtained by applying an element of a finite subgroup of $\mathrm{O}(d)$ (cyclic for $d=2$, octahedral for $d=3$) either to a single map $\mathbf{V}_e$ or to the frame of a single node stalk, which possibly corrects errors shared by all incident maps. The best candidate is accepted and the alternating procedure resumes, refining the maps beyond the grid resolution.
\section{Numerical Results}

\begin{figure}[h!]
    \centering
    \includegraphics[width=1\linewidth]{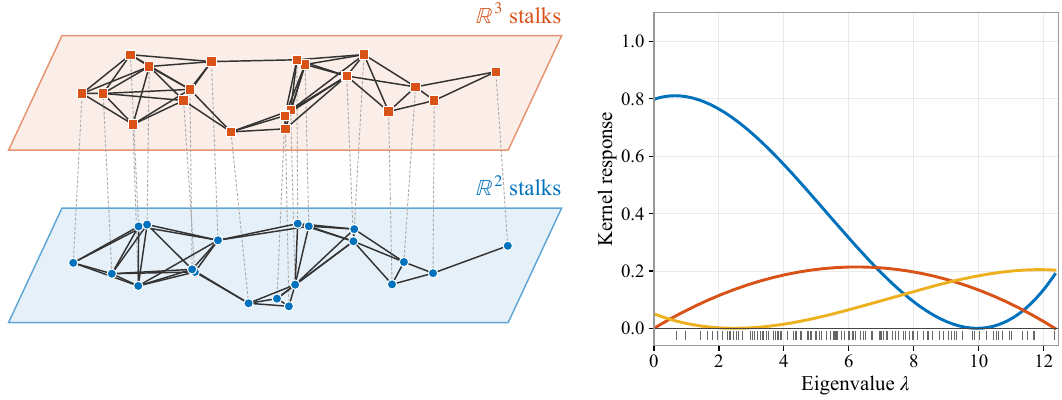}
    \caption{System network (left) and generating kernels (right).}
    \label{fig:system_model}
\end{figure}
\begin{figure*}[t!]
    \centering
    \includegraphics[width=0.9\linewidth]{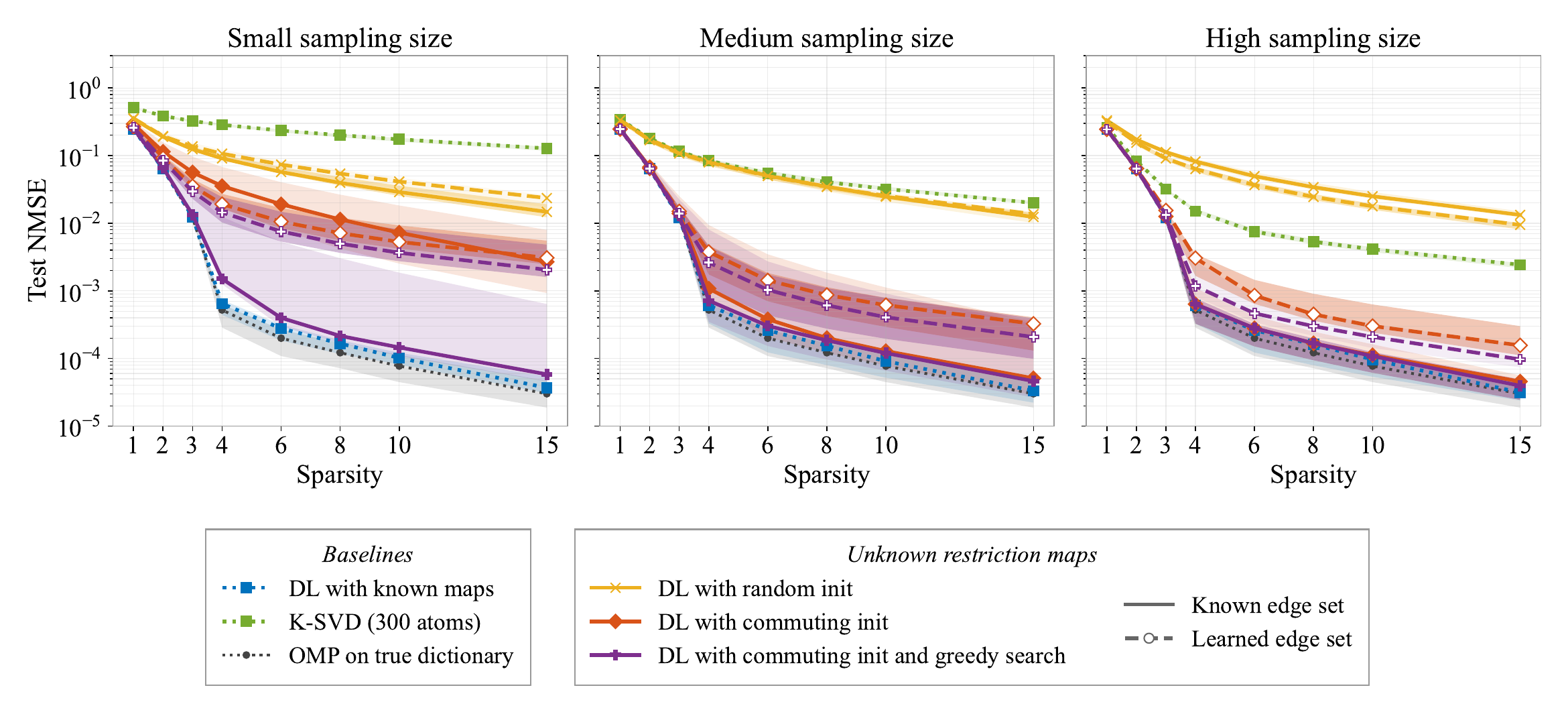}
    \caption{Reconstruction error across sparsity levels, at different data availability regimes, for the considered methods and their ablations (median and interquartile range over 10 realizations).}
    \label{fig:results}
\end{figure*}

\begin{table}[t]
  \centering
  \footnotesize
  \caption{Edge-set recovery: AUPRC of the learned edge selectors after 10 and 100
  iterations and at the end of training. Median over 10 realizations. Chance level: 0.163.}
  \label{tab:edge_auprc}
  \setlength{\tabcolsep}{0pt}
  \begin{tabular*}{\columnwidth}{@{\extracolsep{\fill}}l*{9}{c}@{}}
    \toprule
    & \multicolumn{3}{c}{DL, Commuting init.}
    & \multicolumn{3}{c}{DL, Random init.}
    & \multicolumn{3}{c}{DL, Greedy search} \\
    \cmidrule(lr){2-4}\cmidrule(lr){5-7}\cmidrule(l){8-10}
    Data & 10 & 100 & End & 10 & 100 & End & 10 & 100 & End \\
    \midrule
    Small  & $\mathbf{.942}$ & $\mathbf{.945}$ & $.980$
           & $.841$ & $.862$ & $.896$
           & $\mathbf{.942}$ & $\mathbf{.945}$ & $\mathbf{.993}$ \\
    Medium & $\mathbf{.995}$ & $\mathbf{1.00}$ & $\mathbf{1.00}$
           & $.950$ & $.978$ & $.968$
           & $\mathbf{.995}$ & $\mathbf{1.00}$ & $\mathbf{1.00}$ \\
    High   & $\mathbf{.999}$ & $\mathbf{1.00}$ & $\mathbf{1.00}$
           & $.974$ & $.992$ & $.995$
           & $\mathbf{.999}$ & $\mathbf{1.00}$ & $\mathbf{1.00}$ \\
    \bottomrule
  \end{tabular*}
\end{table}

\spara{Synthetic setup.} We consider the two-layer sheaf in Fig.~\ref{fig:system_model}, whose base graph has $2\times 20$ nodes with stalks $\mathbb{R}^2$ (first layer) and $\mathbb{R}^3$ (second layer), for a total dimension $N=\sum_{v}d_v=100$. Intra-layer restriction maps are drawn uniformly from $\mathrm{SO}(2)$ and $\mathrm{SO}(3)$, while inter-layer ones are isometric embeddings $\mathbf{V}_e\in\mathrm{St}(3,2)$. The ground-truth dictionary $\mathbf{D}_{\mathcal{F}}=[\mathbf{D}_1,\dots,\mathbf{D}_R]$ has $R=3$ polynomial kernels of order $K=3$, i.e., $RN=300$ atoms. Noiseless signals $\mathbf{x}_t=\mathbf{D}_{\mathcal{F}}\mathbf{s}_t$ are generated with $T_0=4$ i.i.d.\ standard Gaussian nonzeros at uniformly random positions. We train on $T$ signals with $T/N\in\{1.5,5,15\}$, and consider 10 realizations of the proposed experimental setup.

\spara{Metrics and baselines.} Test signals are sparse-coded by OMP~\cite{tropp2007signal} with each learned dictionary at varying sparsity levels, and we report $\mathrm{NMSE}=\|\mathbf{X}_{\mathrm{test}}-\mathbf{D}\mathbf{S}\|_F^2/\|\mathbf{X}_{\mathrm{test}}\|_F^2$ for 10000 test signals. For topology recovery, Table~\ref{tab:edge_auprc} reports the Area Under the Precision-Recall Curve (AUPRC) of the continuous edge selectors $a_e\in[0,1]$. We compare against K-SVD~\cite{aharon2006k} with $300$ atoms (matching the size of $\mathbf{D}_{\mathcal{F}}$, but agnostic to the sheaf) and against OMP on the true dictionary as an oracle reference. Finally, we ablate the commuting initialization (vs.\ random) and the local search (vs.\ the non-greedy algorithm).

\spara{Results.}
Compression-reconstruction results are reported in Fig.~\ref{fig:results}. 
As expected, when the sheaf is known exactly, the algorithm learns a dictionary whose compression performance is close to that of the true one. When the restriction maps are jointly estimated on the ground-truth graph, the commutation-based initialization consistently outperforms random initialization and nearly reaches the oracle as the sample size grows. In the scarce-data regime, adding the proposed greedy local search closes the remaining gap, which shows that it effectively mitigates the nonconvexity of the problem. When the edge set is also estimated, performance drops noticeably in the small-sample regime. In the remaining regimes it stays stable, and the gap to the oracle narrows almost to be within the statistical uncertainty of the experiments.
As reported in Table~\ref{tab:edge_auprc}, the AUPRC is already high after the first few iterations and remains stable along the training trajectory for all methods. The proposed initialization and greedy search yield substantial gains over random initialization, and all variants recover the sparsity pattern of the network well above chance level. 

\section{Conclusions}

In this work, we proposed a dictionary learning framework for sheaf signals, i.e., network signals exhibiting heterogeneity at both the local and the global scale. Extending graph-based approaches, we generalized the notion of localization to sheaves and designed a pipeline in which the sheaf is learned jointly with the dictionary. To mitigate the complexity of the resulting problem, we proposed dedicated initialization and local search procedures. Synthetic experiments ablating these components confirmed their contribution, as well as the effectiveness of the whole pipeline across different data availability regimes. Future work will investigate smoother topology refinement techniques, more general classes of sheaves, and unions of multiple sheaves, each capturing different aspects of the local geometry and of the diffusion processes underlying the observed data.
\balance
\bibliographystyle{settings/bibstile}
\bibliography{settings/bibliography}
\end{document}